\documentclass[10pt,twocolumn,letterpaper]{article}

\usepackage[pagenumbers]{cvpr} %

\definecolor{cvprblue}{rgb}{0.21,0.49,0.74}
\usepackage[pagebackref,breaklinks,colorlinks,allcolors=cvprblue]{hyperref}
\usepackage{booktabs,array,colortbl}
\usepackage{graphicx}
\usepackage{amsmath,amssymb}
\usepackage{algorithm}
\usepackage{algpseudocode}
\usepackage{capt-of}
\usepackage{xcolor}
\definecolor{fullcolumn}{HTML}{E3F0FA}
\newcolumntype{F}{>{\columncolor{fullcolumn}}c}
\newcommand{\resulttable}{\footnotesize\setlength{\tabcolsep}{1.1pt}\renewcommand{\arraystretch}{1.00}}
\newcommand{\best}[1]{\textcolor{red}{\textbf{#1}}}
\newcommand{\secondbest}[1]{\textcolor{blue}{\underline{#1}}}
\newcommand{\methodname}{AwakenWM}

\title{AwakenWM: Scaling Video World Models by Eliciting Broad Visual Dynamics}

\author{%
Shuyu Wang\textsuperscript{1,2*}\quad
Bin Chen\textsuperscript{2*}\quad
Jiahao Zhan\textsuperscript{2,3}\\
Xuanyu Zhang\textsuperscript{1,2}\quad
Shijie Zhao\textsuperscript{2\ensuremath{\ddagger}}\quad
Jian Zhang\textsuperscript{1\ensuremath{\dagger}}\\[3pt]
\textsuperscript{1}Peking University\qquad
\textsuperscript{2}ByteDance Inc.\qquad
\textsuperscript{3}MMLab, CUHK
}

\begin{document}

\twocolumn[{%
    \renewcommand\twocolumn[1][]{#1}
    \maketitle

    \vspace{-32pt}
    \begin{center}
        \includegraphics[width=\textwidth]{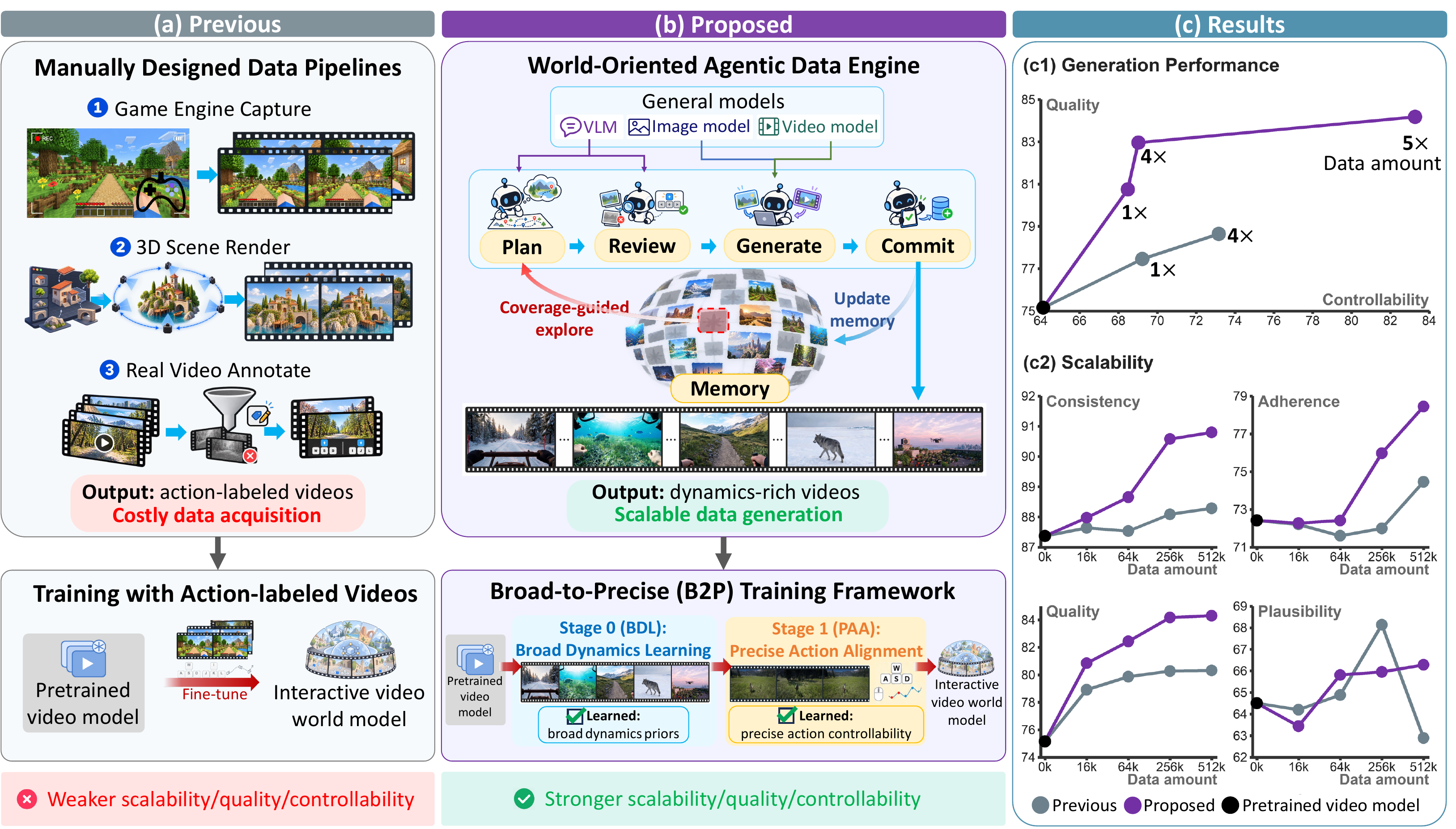}
\vspace{-20pt}
\captionof{figure}{%
    \textbf{\methodname{} improves interactive video world models by eliciting broad visual dynamics from general-purpose models.}
    \textbf{(a)} Previous approaches \cite{matrixgame,lingbotworldv2} rely on costly action-labeled videos acquired through manually designed pipelines, limiting data scalability and scene coverage. \textbf{(b)} \methodname{} enables scalable training through diverse videos generated by agentic elicitation of general models' world knowledge and broad-to-precise training, which learns dynamics priors before action alignment with limited precise supervision. \textbf{(c)} AwakenWM yields greater gains than previous paradigm, demonstrating an effective scaling path beyond costly labeled data for training.
}
        \label{fig:teaser}
    \vspace{5pt}
    \end{center}
}]

\begingroup
\renewcommand{\thefootnote}{*}
\footnotetext{These authors contributed equally to this work.}
\renewcommand{\thefootnote}{\ensuremath{\dagger}}
\footnotetext{Corresponding author.}
\renewcommand{\thefootnote}{\ensuremath{\ddagger}}
\footnotetext{Project leader.}
\endgroup

\begin{abstract}
Video world models predict future video frames conditioned on current visual state and input actions. Many approaches adapt pretrained video models into interactive video world models by fine-tuning them on some carefully curated action-labeled videos. However, acquiring such data often requires costly scene construction, data collection, and annotation, limiting scene diversity and generalization to unseen new environments. To address this challenge, we propose \textbf{\methodname{}}, which combines the Broad-to-Precise (B2P) training framework with a World-Oriented Agentic Data Engine (W-ADE) to scale up video world model training by awakening and transferring the broad visual dynamics knowledge from general-purpose models. To exploit this knowledge for training, W-ADE uses coverage-guided exploration to identify underexplored combinations of scenes and intended actions, then directs general-purpose models to generate videos for them. Within B2P training, a Broad Dynamics Learning (BDL) stage first learns broad visual dynamics priors from these videos, and Precise Action Alignment (PAA) subsequently aligns these priors with input actions using limited precise action supervision. Experiments exhibit that scaling W-ADE-generated BDL data consistently improves continuous control in unseen scenes under fixed precise action supervision, establishing an effective scaling axis beyond costly action-labeled data. With only 780 hours of training videos, our \methodname{} achieves competitive performance on WBench, while delivering 2.8$\times$ data efficiency of representative previous method SolarWM. Project page: \url{https://wwwsy03.github.io/AwakenWM/}.\end{abstract}
\section{Introduction}
\label{sec:intro}
Interactive video world models~\cite{hyworld,h3world,joyaivideowm,dreamxworld} generate future video frames conditioned on the current visual state and input actions, enabling continuous interaction with generated visual environments. By connecting perception, decision-making, and video generation, these models support embodied intelligence, interactive content creation, immersive entertainment, and real-world agent interaction. Such applications require accurate action-conditioned dynamics, timely visual responses, and coherent scenes and motion under continuous actions. Meeting these requirements across diverse scenes remains a key challenge.

While video generation models have been applied to a variety of downstream tasks~\cite{yang2026gencompositor,yang2026univoe,yang20264dvd,li2026omnidrag,cheng2026360explorer}, many methods fine-tune pretrained video generators~\cite{wan,minimax,hunyuanvideo,cogvideox,ltxvideo} on curated action-labeled videos to build video world models responsive to input actions. Such data typically comes from: (1) jointly recording observations and actions in games or simulators~\cite{abotworld,scope}; (2) rendering accurately action-labeled videos with graphics engines or controllable 3D scenes~\cite{worldrover,cam,matrixgame20}; and (3) approximately labeling real-world videos through camera motion recovery, trajectory estimation, and manual filtering~\cite{sekai,sekai2}. The first two provide precise labels, but available environments and assets constrain scene coverage; expansion requires costly, time-consuming construction and further data collection. The third covers more diverse scenes, but strict filtering leaves only a small fraction suitable for precise action supervision. These constraints hinder video world model scalability and generalization across diverse scenes.

Interactive video world models need both broad visual dynamics knowledge and accurate responses to input actions. The former concerns how motion, including camera movement, changes the visual world, while the latter requires precise links between actions and visual changes. Rather than learning both from costly action-labeled data, we may draw the former from general models’ rich visual knowledge acquired from large-scale data. Video generators have learned temporal scene changes, while image generators and vision-language models offer complementary capabilities in diverse scene construction and visual understanding.
However, general models are trained for broad visual tasks rather than interactive world modeling, so their knowledge is not necessarily focused on relevant scenes and motions or aligned with precise input actions. Direct sampling from video generators may also repeatedly produce similar scenes and motions, leaving much of this knowledge unexplored. An effective approach is therefore needed to systematically uncover relevant visual dynamics knowledge from general models and transfer it into world models with precise responses to a sequence of input actions.

We propose \methodname{} combining \emph{Broad-to-Precise (B2P) Training Framework} and the \emph{World-Oriented Agentic Data Engine (W-ADE)} to scale video world models by transferring general models’ broad visual dynamics knowledge into precise action-controllable world models. In Stage 0 of B2P, \emph{Broad Dynamics Learning (BDL)} learns broad visual dynamics priors from diverse generated videos without requiring precise action labels, exposing the model to broader visual dynamics than action-labeled data alone can cover. In Stage 1 of B2P, \emph{Precise Action Alignment (PAA)} uses limited precise action supervision to learn accurate input-action responses from these priors. This separation enables precise control across more scenes without continually expanding costly action-labeled datasets.
To supply diverse BDL training videos, W-ADE systematically explores general models’ visual dynamics knowledge through coverage-guided agentic exploration. Instead of random generation, an agent tracks scene-motion coverage, identifies underexplored regions, and plans targeted exploration. It reviews plans before generation, orchestrates image and video generation tools, and records accepted results to guide subsequent exploration. This closed loop reduces repeated content and progressively uncovers broader visual dynamics knowledge from general models. Extensive experiments on WBench validate the effectiveness and scalability of \methodname{}. Our contributions are as follows:
\begin{itemize}
    \item We propose \methodname{}, a new approach to scaling video world models by transferring general models’ broad visual dynamics, reducing reliance on costly action-labeled data.

    \item We introduce \emph{Broad-to-Precise Training Framework}: BDL establishes broad visual dynamics priors, and PAA builds on them to learn accurate input-action responses with limited precise supervision.

    \item We design \emph{World-Oriented Agentic Data Engine}, which systematically uncovers general models’ broad visual dynamics knowledge through coverage-guided iterative planning, tool use, and feedback-driven refinement.

    \item Experiments show that scaling BDL with W-ADE-generated videos consistently improves performance, establishing an effective video world model scaling axis. With 780 hours of training video, \methodname{} achieves competitive performance on WBench and is $2.8\times$ as data-efficient as SolarWM.
\end{itemize}
\vspace{-4pt}
\section{Related Work}
\vspace{-5pt}
\label{sec:relatedwork}
\paragraph{Interactive Video World Models} simulate environment dynamics by generating future visual frames in response to sequential user inputs. Early work explored interactive generation through learned latent actions~\cite{genie} and explicit actions~\cite{gamengen,dimond,ivideogpt}, while subsequent methods adapted video generators through action conditioning and causal modeling~\cite{gamefactory,vid2world,forgewm}. Richer, more precise control is explored via conditioning schemes~\cite{zing05,wonder,joyaivideowm,gamegen}, including camera conditioning~\cite{hunyuangamecraft,sanawm,dreamxworld,worldcam,abotworld,motionctrl,cameractrl,cameractrl2}, keyboard-mouse conditioning~\cite{matrixgame,matrixgame20,matrixgame30,hyworld,oasis,mineworld}, and language-based action control~\cite{yume15,h3world}. Recent works extend interaction to character behaviors, social responses, and environment events~\cite{lingbotworldv2,helloworld,worldcraft,worldplay2}, while Matrix-Game 4.0~\cite{matrixgame4} combines executable game engines with streaming neural rendering. Many methods that learn to respond to explicit input actions rely on action-labeled videos to associate those actions with visual changes. Extending such supervision across diverse scenes requires costly scene construction, collection, and annotation, limiting the scalability of interactive video world models across diverse scenes.

\vspace{-8pt}
\paragraph{Data-Driven Scaling of Visual World Models.}
Motivated by the difficulty of constructing interaction data and the success of scaling in language and vision-language models, related work explores broad visual data to improve representations and dynamics~\cite{mvp,vc1}. MAE and V-JEPA learn transferable features from unlabeled images and videos through masked reconstruction and latent feature prediction~\cite{mae,vjepa,videomae,videomae2}.
V-JEPA 2~\cite{vjepa2} scales action-free pretraining to over one million hours of internet video, then trains an action-conditioned predictor for robot planning with less than 62 hours of robot interaction data. Scaling action-labeled human videos improves transfer to dexterous manipulation in EgoScale~\cite{egoscale}, while scaling action-free videos with fixed action-labeled supervision improves cross-embodiment generalization in Dyna-2~\cite{dyna2}. These findings suggest that broad visual experience can improve action-related capabilities without proportional increases in action-labeled data~\cite{dreamdojo,gr1,r3m,vip}. Generated videos offer another training source: DreamGen and Wh0 explore their use for robot policy learning via pseudo-action recovery and motion reconstruction, respectively~\cite{dreamgen,wh0}.
For interactive video world models, however, scaling still largely relies on expanding collected and annotated data. Matrix-Game 3.0's infinite data engine combines RL-guided Unreal Engine exploration, automated AAA-game recording, and real-world video annotation~\cite{matrixgame30}. Sekai~\cite{sekai} expands coverage through diverse long videos; Sekai2~\cite{sekai2} adds time-aligned dynamic descriptions and panoramic observations with repeated visits. SolarWM unifies geometric and temporal supervision across 1.43 million clips from multiple sources~\cite{solarwm}. These pipelines expand scene and motion coverage, but further scaling requires substantial collection, processing, and annotation, motivating more efficient scaling approaches.
\vspace{-4pt}
\section{Method}
\begin{figure*}[t]
    \centering
    \includegraphics[width=\textwidth]{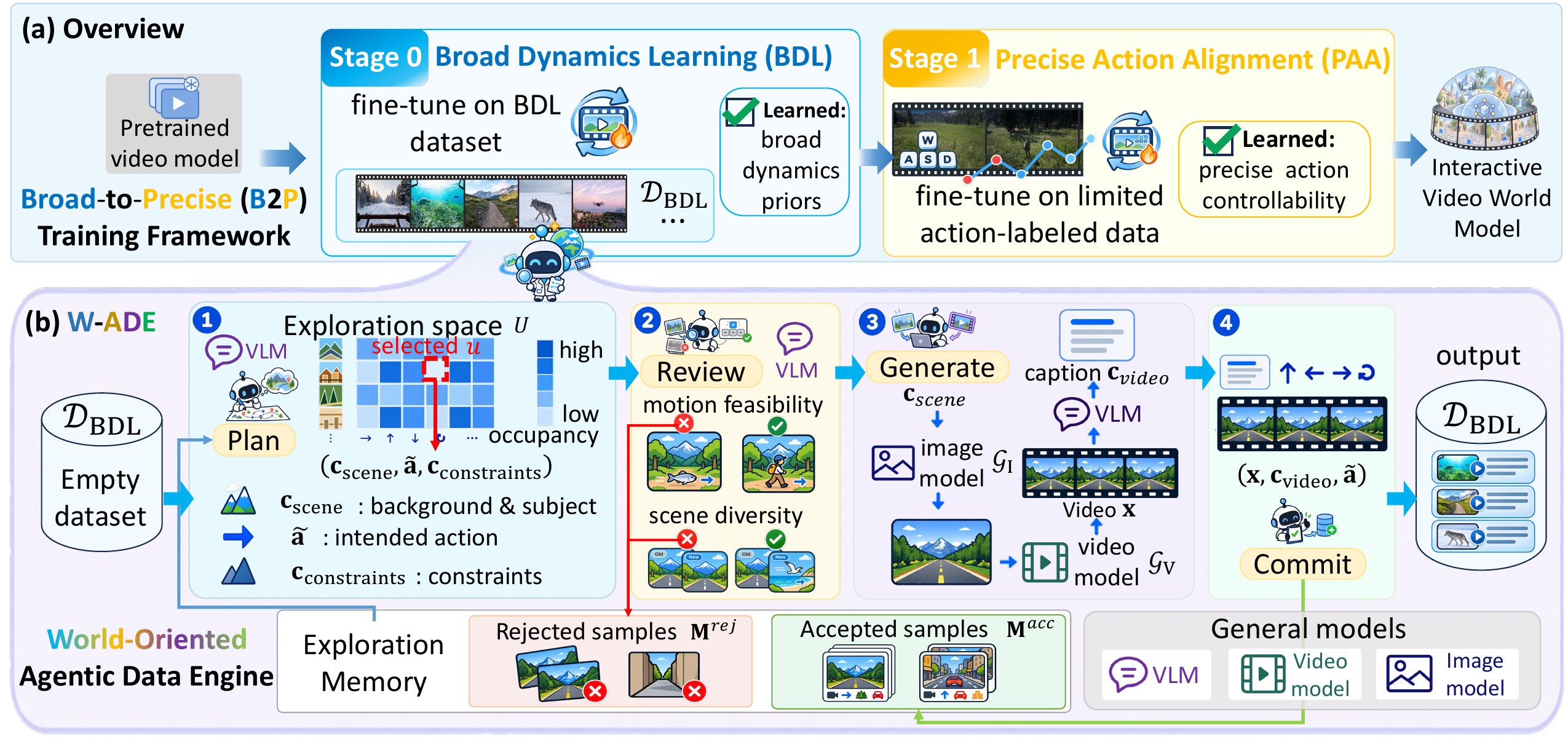}
    \vspace{-20pt}
    \caption{
\textbf{Illustration of our proposed \methodname{} method.}
\textbf{(a)} B2P learns broad dynamics priors through BDL, then aligns
them with input actions through PAA using limited precise supervision.
\textbf{(b)} W-ADE elicits broad world dynamics knowledge from general
models through coverage-guided agentic exploration, constructing a dataset for BDL that covers diverse scenes and their visual dynamics.}
\vspace{-15pt}
    \label{fig:method}
\end{figure*}

\vspace{-5pt}
An interactive video world model generates future video frames from observed frames and input actions. Let $\mathbf{x}=[\mathbf{x}[0],\ldots,\mathbf{x}[T-1]]$ denote a video and $\mathbf{a}_{0:T-2}$ the corresponding action sequence. The model predicts future frames $\mathbf{x}[t+1:T-1]$ conditioned on observed frames $\mathbf{x}[0:t]$ and actions $\mathbf{a}_{t:T-2}$, modeled by $p_{\boldsymbol{\theta}}(\mathbf{x}[t+1:T-1]\mid\mathbf{x}[0:t],\mathbf{a}_{t:T-2})$. Generated frames can become visual context for subsequent actions.
The cost of scaling precise action-labeled data across diverse scenes limits video world model scalability. To address this bottleneck, AwakenWM adopts Broad-to-Precise (B2P) training (Fig.~\ref{fig:method}a): Broad Dynamics Learning (BDL) learns broad visual dynamics priors from generated videos with coarse motion intents, while Precise Action Alignment (PAA) subsequently aligns these priors with input actions using limited precise supervision (Sec.~\ref{sec:b2p}). To scale BDL, we introduce the World-Oriented Agentic Data Engine (W-ADE; Fig.~\ref{fig:method}b), which uses coverage-guided agentic exploration to uncover broad visual dynamics knowledge from general models and produce diverse scene-motion videos (Sec.~\ref{sec:wade}).

\vspace{-5pt}
\subsection{Broad-to-Precise Training Framework}
\vspace{-5pt}
\label{sec:b2p}
Interactive video world models require both broad visual dynamics knowledge across scenes and precise responses to input actions. The former can be learned from videos with coarse motion intents, while the latter requires frame-aligned action supervision. B2P separates these objectives: BDL learns broad dynamics priors from diverse generated videos, and PAA refines action control on a limited set of videos with precise, frame-aligned action annotations.
\vspace{-10pt}
\paragraph{Stage 0: Broad Dynamics Learning.}
BDL aims to learn broad visual dynamics priors from scene evolution under different motions across diverse environments. We use videos covering diverse scene--motion combinations, each paired with a text description and an intended action:
\begin{equation}
    \mathcal{D}_{\mathrm{BDL}}
    =\{(\mathbf{x}_i,\mathbf{c}_{\mathrm{video},i},
    \tilde{\mathbf{a}}_i)\}_{i=1}^{N_{\mathrm{BDL}}}.
\end{equation}
Here $\mathbf{x}_i$ is a video, $\mathbf{c}_{\mathrm{video},i}$ is its text description, and $N_{\mathrm{BDL}}$ is the number of training samples. W-ADE specifies the intended action $\tilde{\mathbf{a}}_i$ during video generation. To use the same camera-conditioning interface in both stages, we map each intent to a predefined representative camera trajectory. This trajectory encodes the coarse directional intent specified in the video-generation prompt, without requiring precise, frame-by-frame camera-pose annotations. We fine-tune a pretrained video model on $\mathcal{D}_{\mathrm{BDL}}$, conditioned on the initial frame $\mathbf{x}[0]$, text $\mathbf{c}_{\mathrm{video}}$, and intended action $\tilde{\mathbf{a}}$ encoded through this mapping, using the flow matching loss:
\begin{equation}
\begin{aligned}
    \mathcal{L}_{\mathrm{BDL}}
    =\mathbb{E}\Big[
    \big\|
    v_{\boldsymbol{\theta}}(\mathbf{z}_{\tau},\tau;
    \mathbf{x}[0],\mathbf{c}_{\mathrm{video}},\tilde{\mathbf{a}})
    -(\mathbf{z}_1-\mathbf{z}_0)
    \big\|_2^2
    \Big],\\
    \mathbf{z}_1=\mathcal{E}(\mathbf{x}),\quad
    \mathbf{z}_{\tau}=(1-\tau)\mathbf{z}_0+\tau\mathbf{z}_1.
\end{aligned}
\end{equation}
Here, $\mathbf{z}_0\sim\mathcal{N}(\mathbf{0},\mathbf{I})$ is Gaussian noise, $\tau\sim\mathcal U(0,1)$ is the flow timestep, $\mathcal E$ encodes videos into latents, and $v_{\boldsymbol\theta}$ predicts flow velocity. The learned parameters $\boldsymbol{\theta}_{\mathrm{B}}$ capture broad dynamics priors and initialize the subsequent PAA stage.
\vspace{-10pt}
\paragraph{Stage 1: Precise Action Alignment.}
Building on BDL’s broad visual dynamics priors, PAA learns accurate
input-action responses from a limited set of videos with precise action labels.
Both stages use the same PRoPE-based camera-conditioning
interface~\cite{prope}, with representative intent trajectories
in BDL and frame-aligned camera trajectories in PAA. Each sample contains a video $\mathbf{x}$, text $\mathbf{c}_{\mathrm{video}}$, and a frame-aligned action sequence $\mathbf{a}$, forming the dataset $\mathcal{D}_{\mathrm{PAA}}=\{(\mathbf{x}_i,\mathbf{c}_{\mathrm{video},i},\mathbf{a}_i)\}_{i=1}^{N_{\mathrm{PAA}}}$, where $N_{\mathrm{PAA}}$ is the number of action-labeled video clips. The videos include sustained actions, switches, and combinations.
We further train the model from $\boldsymbol{\theta}_{\mathrm{B}}$ with a video generation objective conditioned on precise input action sequences:
\begin{equation}
\begin{aligned}
    \mathcal{L}_{\mathrm{PAA}}
    =\mathbb{E}\Big[
    \big\|
    v_{\boldsymbol{\theta}}(\mathbf{z}_{\tau},\tau;
    \mathbf{x}[0],\mathbf{c}_{\mathrm{video}},\mathbf{a})
    -(\mathbf{z}_1-\mathbf{z}_0)\big\|_2^2
    \Big],\\
    \mathbf{z}_1=\mathcal{E}(\mathbf{x}),\quad
    \mathbf{z}_{\tau}=(1-\tau)\mathbf{z}_0+\tau\mathbf{z}_1.
\end{aligned}
\end{equation}
By learning precise links between actions and visual changes, the model responds to current actions and adjusts future dynamics accordingly when input actions change.

B2P thus extends precise control beyond action-labeled scenes to new environments covered by BDL.

\subsection{World-Oriented Agentic Data Engine}
\label{sec:wade}
The breadth of BDL’s visual dynamics priors depends on the scene and motion diversity of its training videos. General models offer a rich source of such dynamics, but direct sampling may repeatedly generate similar content, leaving much of this knowledge unexplored. W-ADE therefore uses coverage-guided agentic exploration to systematically uncover diverse visual dynamics from general models and construct diverse scene--motion training videos for BDL.
\vspace{-10pt}
\paragraph{Overview.}
Exploring diverse visual dynamics requires not only generating varied content but also identifying which types of scenes and motions remain underexplored.
To make such coverage gaps identifiable, we organize exploration along dimensions that characterize different types of visual dynamics.
Specifically, we consider viewpoint, intended action, and environment category, and define their combinations as exploration conditions.
Each condition is represented as $u=(\nu,\tilde{\mathbf{a}},\eta)\in\mathbf{U}$, where $\nu$, $\tilde{\mathbf{a}}$, and $\eta$ denote the three dimensions, respectively, and $\mathbf{U}$ is the space of all such conditions.
Each exploration condition accommodates distinct backgrounds and, in third-person views, different visible subjects.
Tracking progress across conditions allows the agent to direct exploration toward underexplored combinations.
However, condition-level coverage alone cannot prevent repeated content within the same condition.
The agent therefore uses previously accepted scenes and rejection reasons to plan distinct content compatible with the intended action.
The process follows a \textit{Plan}, \textit{Review}, \textit{Generate}, and \textit{Commit} loop, in which the agent selects a condition, plans a scene, checks diversity and scene--motion compatibility, calls generation models after approval, and records results to guide the next round of exploration.
\vspace{-10pt}
\paragraph{Plan.}
To allocate exploration effort across conditions, we assign each condition $u$ a target count $Q^u>0$.
At round $k$, $s_k^u$ counts submitted generation tasks, and $r_k^u$ counts reserved tasks not yet submitted.
The quota occupancy is $o_k^u=(s_k^u+r_k^u)/Q^u$.
Among conditions with remaining quota, the agent selects the one with the lowest occupancy and reserves quota for the current task. Ties favor lower occupied counts.
Counting reserved tasks prevents parallel tasks from repeatedly targeting the same coverage gap.
After selecting a condition, the agent uses exploration memory to plan specific content.
Accepted memory $\mathbf{M}_k^{acc}$ records successful samples’ scenes under each condition $u$, helping the agent plan content distinct from previous samples.
Rejection memory $\mathbf{M}_k^{rej}$ stores short failure reasons or category labels, such as repeated content or insufficient motion space, to help later plans avoid similar problems.

Using a VLM, the agent constructs a plan
$\mathbf{p}=(\mathbf{c}_{\mathrm{scene}},\tilde{\mathbf{a}},
\mathbf{c}_{\mathrm{constraints}})$ from the selected condition $u$
and recent memory. The selected condition fixes the viewpoint, intended action, and environment category. The constraints $\mathbf{c}_{\mathrm{constraints}}$ express predefined requirements for the intended action and environment category, including the space and visual references needed to support the intended action. Within these constraints, the agent plans $\mathbf{c}_{\mathrm{scene}}$, describing the background from the subject's viewpoint for first-person views and both the background and the visible subject for third-person views.
For example, for forward translation in a third-person water scene, the planner may place a diver facing open water beside a reef. The open water leaves the path ahead unobstructed, and the reef provides a fixed reference against which forward motion is visible.
\vspace{-12pt}
\paragraph{Review.}
Before generation, the agent uses a VLM to assess scene diversity and check whether the proposed scene satisfies the constraints for the intended action.
The review returns a decision and reasons.
Reasons for rejection are recorded in $\mathbf{M}_k^{rej}$.
The scene description in an accepted plan incorporates these constraints for image generation.

\vspace{-12pt}
\paragraph{Generate.}
To exploit complementary knowledge from general models, W-ADE decouples scene construction from motion generation. An image model renders the planned scene with rich visual details, while a video model generates its evolution conditioned on the intended action, enabling exploration of diverse scene--motion combinations:
\begin{equation}
    \mathbf{x}[0]
    =\mathcal{G}_{\mathrm{I}}(\mathbf{c}_{\mathrm{scene}}),
    \qquad
    \mathbf{x}
    =\mathcal{G}_{\mathrm{V}}
    \bigl(\mathbf{x}[0],\mathbf{c}_{\mathrm{action}}\bigr).
\end{equation}
Here, $\mathcal{G}_{\mathrm{I}}$ and $\mathcal{G}_{\mathrm{V}}$ are the image and video models, respectively, and $\mathbf{c}_{\mathrm{action}}$ describes the intended action $\tilde{\mathbf{a}}$.
A VLM describes the generated content as $\mathbf{c}_{\mathrm{video}}$, forming the corresponding training sample $(\mathbf{x},\mathbf{c}_{\mathrm{video}},\tilde{\mathbf{a}})$ for BDL.
\vspace{-12pt}
\paragraph{Commit.}
Completed videos with descriptions are added to $\mathcal{D}_{\mathrm{BDL}}$, and their scenes are recorded under the corresponding conditions in accepted memory.
Task submission and reservation states are updated to guide subsequent condition selection.
New accepted records and review rejection reasons guide later planning to reduce repeated content and incompatible scene designs.
This loop uses exploration progress to select conditions and content feedback to improve scene plans, collecting visual dynamics across diverse combinations of scenes and motions for BDL training.

\begin{figure*}[t]
  \centering
  \vspace{-10pt}
\includegraphics[width=\textwidth]{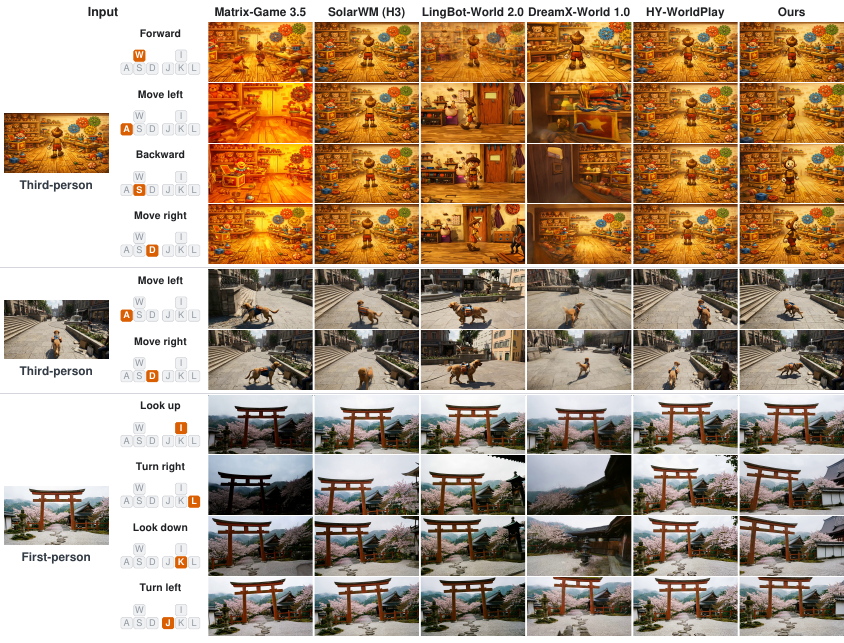}
\vspace{-20pt}
  \caption{\textbf{Qualitative comparison} among six methods.
Video frames from all the compared approaches are shown at matching indices.}
  \label{fig:qualitative_comparison}
  \vspace{-15pt}
\end{figure*}
\vspace{-4pt}
\section{Experiments}
\label{sec:experiments}

\begin{table}[t]
\centering
\caption{\textbf{Quantitative comparison} on WBench navigation. The best results are in \textcolor{red}{\textbf{bold}}
and the second-best are \textcolor{blue}{\underline{underlined}}.}
\vspace{-8pt}
\label{tab:wbench_comparison}
\setlength{\tabcolsep}{1pt}
\renewcommand{\arraystretch}{1.30}
\setlength{\aboverulesep}{0pt}
\setlength{\belowrulesep}{0pt}
\setlength{\abovetopsep}{0pt}
\footnotesize
\begin{tabular*}{\linewidth}{@{\extracolsep{\fill}}lcccccc@{\hspace{4pt}}|@{\hspace{4pt}}c@{}}
\toprule
Method & Avg. & Qual. & Set. & Inter. & Cons. & Phys. & \#Param. \\
\midrule
Matrix-Game 3.5 & 76.43 & 79.95 & 73.96 & \textcolor{blue}{\underline{82.87}} & 88.27 & 57.08 & 5B \\
SolarWM (Wan2.2) & 73.86 & 78.91 & 64.79 & 79.52 & 88.19 & 57.87 & 5B \\
SolarWM (H3) & 75.72 & 78.58 & 70.20 & 77.16 & \textcolor{blue}{\underline{89.44}} & 63.23 & 33B \\
LingBot-World 2.0 & \textcolor{blue}{\underline{77.77}} & \textcolor{blue}{\underline{82.06}} & \textcolor{red}{\textbf{79.90}} & 76.87 & 88.44 & 61.57 & 14B \\
DreamX-World & 75.45 & 78.71 & 72.71 & 82.42 & 86.38 & 57.01 & 5B \\
H3-World & 72.67 & 78.88 & 68.46 & 63.13 & 87.80 & 65.10 & 33B \\
HY-WorldPlay & 75.37 & 80.77 & 70.22 & 72.00 & 87.90 & \textcolor{blue}{\underline{65.96}} & 8B \\
\midrule
Ours & \textcolor{red}{\textbf{80.71}} & \textcolor{red}{\textbf{84.31}} & \textcolor{blue}{\underline{78.45}} & \textcolor{red}{\textbf{83.73}} & \textcolor{red}{\textbf{90.80}} & \textcolor{red}{\textbf{66.28}} & 5B \\
\bottomrule
\end{tabular*}
\vspace{-15pt}
\end{table}

\subsection{Experimental Setup}
\label{sec:experimental_setup}
\paragraph{Implementation details.}
We implement \methodname{} using the minWM training framework~\cite{minwm}, initialize the model from Wan2.2-TI2V-5B~\cite{wan}, and incorporate camera conditioning through PRoPE~\cite{prope}.
We first perform BDL on 512,000 W-ADE-generated videos for 2,000 steps with a batch size of 256, then perform PAA on 42,000 action-switching gameplay clips from ABot-World-Explorer-500h~\cite{abotworld} for 1,000 steps with a batch size of 128, using temporally aligned action supervision.
Both stages fine-tune the full diffusion Transformer (DiT) with a flow-matching objective while keeping the VAE and text encoder frozen, using 81-frame, 720p videos and AdamW with a learning rate of $1\times10^{-5}$.
For data construction, W-ADE uses Seed 2.0 Lite \cite{seed20} and Seed 2.1~\cite{seed21} Lite for vision-language modeling, Seedream 5.0 Lite~\cite{seedream50} for image generation, and Seedance 2.0 \cite{seedance20}, Seedance 2.5~\cite{seedance25}, Wan2.2-I2V-A14B~\cite{wan}, and Cosmos~\cite{cosmos} for video generation.
We specify ten intended BDL actions: six translations (forward, backward, left, right, up, and down), look up/down, and turn left/right, each mapped to a predefined representative camera trajectory.
We combine these actions with two viewpoints (first-person and third-person) and three environment categories (land, water, and air), yielding 60 exploration conditions in $\mathbf{U}$ that guide the agent’s scene planning.
Within each condition, the agent proposes a background and a specific subject. The subject can be a human, animal, robot, or vehicle and is visible in third-person views.
\vspace{-8pt}
\paragraph{Evaluation protocol.}
We evaluate \methodname{} on WBench's navigation split~\cite{wbench}, matching our task of navigation-conditioned interactive video generation.
All methods receive identical initial frames, text prompts, and action sequences to generate 81-frame, 720p videos.
Following the official evaluation protocol, we report 19 metrics across five dimensions: Quality measures perceptual video quality; Setting assesses adherence to the specified scene and subject; Interaction evaluates navigation accuracy and cross-turn action consistency; Consistency measures subject, background, spatial, and perspective stability and cross-segment continuity; and Physical assesses causal fidelity and visual plausibility.
We follow the official aggregation scheme, averaging the constituent metrics within each dimension and reporting Average as the mean of the five dimension scores.
Appendix~\ref{sec:more_comparisons} provides definitions and scores for all 19 metrics.

\vspace{-3pt}
\subsection{Comparison with Existing Methods}
\vspace{-3pt}
\label{sec:comparison}

We compare our method with Matrix-Game 3.5 Base~\cite{matrixgame35}, both the Wan2.2-TI2V-5B~\cite{wan} and Minimax-H3~\cite{minimax} variants of SolarWM~\cite{solarwm}, LingBot-World 2.0~\cite{lingbotworldv2}, DreamX-World-1.0~\cite{dreamxworld}, H3-World~\cite{h3world}, and HY-WorldPlay~\cite{hyworld}.
Table~\ref{tab:wbench_comparison} reports scores, and Figure~\ref{fig:qualitative_comparison} shows examples.

\vspace{-10pt}
\paragraph{Quantitative comparison.}
\methodname{} achieves 80.71 Average, exceeding the best competing method,
LingBot-World 2.0 (77.77), by 2.94 points. It leads in Quality
(84.31; +2.25), Interaction (83.73; +0.86), Consistency
(90.80; +1.36), and Physical (66.28; +0.32), with margins measured against the best competing method per dimension, and ranks second in Setting, with a score of 78.45 compared with LingBot-World 2.0's leading score of 79.90. Trained on 780 hours of video, 2.8$\times$ less than SolarWM, \methodname{} also surpasses both SolarWM variants.

\vspace{-10pt}
\paragraph{Qualitative comparison.}
In Figure~\ref{fig:qualitative_comparison}, our method accurately follows
the puppet's forward--left--backward--right sequence (Case 1) and
the dog's successive leftward and rightward movements (Case 2),
preserving subject identity and scene coherence. During the backward translation in Case~1, the puppet turns to face the camera before walking toward it. This change in body orientation makes the movement look natural while preserving the requested translation direction. In the shrine scene
(Case 3), our method smoothly follows successive look-up, turn-right,
look-down, and turn-left commands.
Other methods show recurring failures: Matrix-Game 3.5 loses the puppet
and abruptly changes content or appearance in the dog and shrine scenes;
DreamX-World produces excessive motion with subject loss or severe
visual degradation; SolarWM (H3) fails to follow the requested translation sequences in the puppet and dog scenes. LingBot-World 2.0 changes third-person
backgrounds and abruptly darkens the shrine scene, while HY-WorldPlay
shows incoherent third-person subject control and limited shrine
viewpoint motion. Our results combine accurate control, natural
dynamics, and visual consistency.
\vspace{-3pt}
\subsection{Ablation Study}

\paragraph{Effectiveness of the training framework.}
\label{sec:training_framework}
We compare PAA alone (\#1), BDL alone (\#2), mixed training (\#3),
and Full B2P (\#4).
Mixed training runs for 2,500 steps with a batch size of 256. All configurations
share the same initialization and evaluation protocol. Table~\ref{tab:training_framework} reports Average and all five dimensions at 512k BDL; scores at other scales are reported in detail in Appendix~\ref{sec:framework_supp}.

At 512k, Full B2P (\#4) leads in Average and all five dimensions
(Table~\ref{tab:training_framework}). Compared with mixed training (\#3),
its largest gain is in Interaction (+15.62), followed by gains in Quality
and Setting (+3.99 each), Physical (+3.39), and Consistency (+2.51),
raising Average by 5.90 points. The single-stage results clarify the
respective roles of BDL and PAA. BDL alone (\#2) achieves high Quality
(83.72), while PAA alone (\#1) outperforms mixed training in Interaction
(69.23 vs.\ 68.11). Applying the same PAA supervision after BDL raises
Quality from 83.72 to 84.31 and Interaction from 70.20 to 83.73,
14.50 points above PAA alone.

\begin{figure}[t]
\centering
\includegraphics[width=\linewidth]{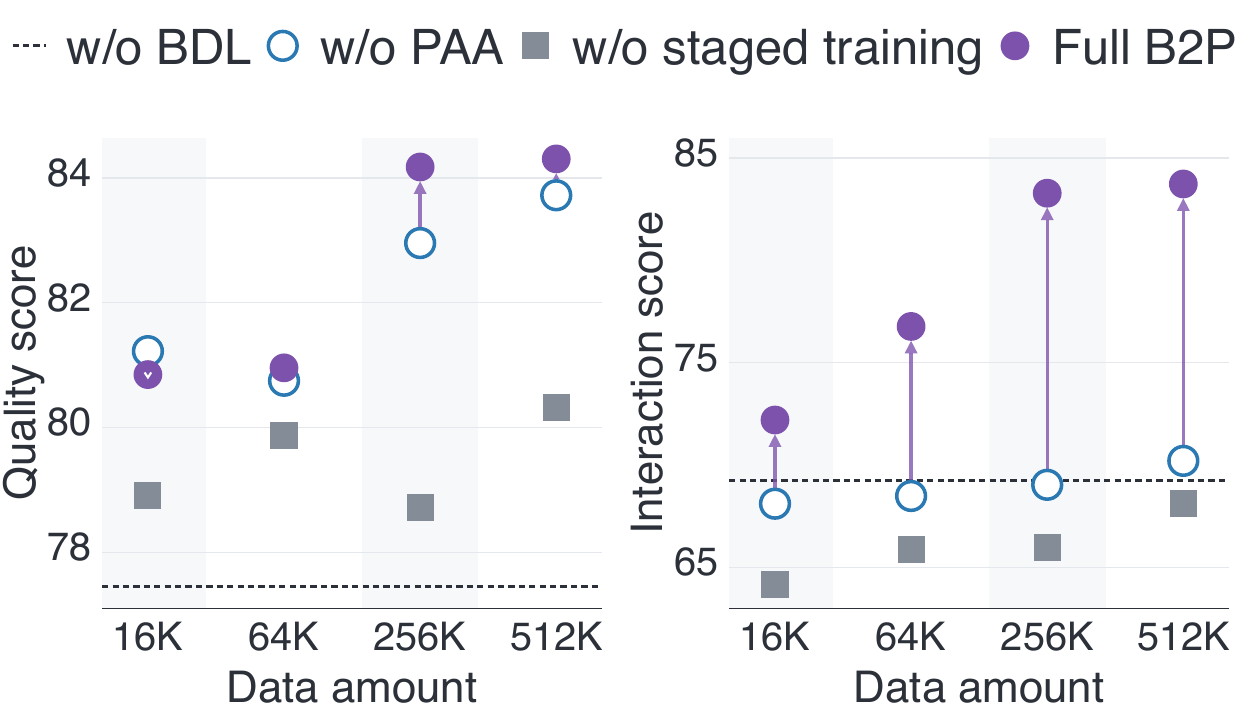}
\vspace{-15pt}
\caption{Training-stage comparison of Quality and Interaction
at four BDL scales. Arrows connect BDL alone to Full B2P; dashed lines show the results of PAA alone, trained on 42k videos.}
\label{fig:training_stage_effects}
\vspace{-5pt}
\end{figure}

Figure~\ref{fig:training_stage_effects} examines these roles at four BDL
scales: 16k, 64k, 256k, and 512k. BDL alone consistently outperforms mixed
training in Quality. Adding PAA further improves Quality at three scales, with a
0.37-point decline at 16k. In Interaction, PAA alone outperforms every
mixed model. Aligning each BDL model on the same 42k PAA videos yields
higher Interaction than PAA alone, with the margin growing from 2.97 at 16k to 14.50 at 512k. Mixed training scores below Full B2P on both
metrics at every scale. BDL first learns visual dynamics across diverse scenes, and PAA then
aligns action inputs with these dynamics, allowing precise supervision
from gameplay to improve control across scenes while preserving
visual quality.
\begin{table}[t]
\centering
\caption{\textbf{B2P ablations} with 512k BDL and 42k PAA videos.
``w/o staged training'' mixes both datasets.
Best and second-best scores are marked in \textcolor{red}{\textbf{bold}}
and \textcolor{blue}{\underline{underline}}. Higher is better.}
\vspace{-8pt}
\label{tab:training_framework}
\setlength{\tabcolsep}{1pt}
\renewcommand{\arraystretch}{1.15}
\small
\begin{tabular*}{\linewidth}{@{\extracolsep{\fill}}clcccccc@{}}
\toprule
\multicolumn{2}{@{}l}{Configuration} & Avg. & Qual. & Set. & Inter. & Cons. & Phys. \\
\midrule
\#1 & w/o BDL & 73.97 & 77.46 & 72.43 & 69.23 & 87.66 & 63.05 \\
\#2 & w/o PAA & \textcolor{blue}{\underline{76.91}} & \textcolor{blue}{\underline{83.72}} & \textcolor{blue}{\underline{75.37}} & \textcolor{blue}{\underline{70.20}} & \textcolor{blue}{\underline{89.25}} & \textcolor{blue}{\underline{66.00}} \\
\#3 & w/o staged training & 74.81 & 80.32 & 74.46 & 68.11 & 88.29 & 62.89 \\
\midrule
\#4 & Full B2P & \textcolor{red}{\textbf{80.71}} & \textcolor{red}{\textbf{84.31}} & \textcolor{red}{\textbf{78.45}} & \textcolor{red}{\textbf{83.73}} & \textcolor{red}{\textbf{90.80}} & \textcolor{red}{\textbf{66.28}} \\
\bottomrule
\end{tabular*}
\vspace{-12pt}
\end{table}

\begin{figure}[t]
    \centering
    \includegraphics[width=\columnwidth]{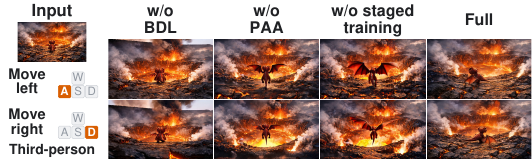}
    \vspace{-15pt}
    \caption{\textbf{Qualitative B2P ablation} at the 512k BDL scale.}
    \label{fig:b2p_dragon}
    \vspace{-12pt}
\end{figure}

In Figure~\ref{fig:b2p_dragon}, when commanded to move left then right,
Full B2P's dragon turns in the requested directions.
With BDL alone or mixed training, the dragon visibly spreads its wings
but makes little commanded lateral movement. With PAA alone,
the dragon moves somewhat left and right, but its pose changes little between commands.

\vspace{-3pt}
\paragraph{Scaling with BDL data.}
\label{sec:phase0_scaling}
We scale BDL data from 16k to 512k videos while keeping the 42k PAA
videos and each stage's training budget fixed, and compare with mixed training using the same data. Appendix~\ref{sec:framework_supp} provides complete results across all evaluated BDL data scales.

\begin{figure}[t]
\centering
\includegraphics[width=\linewidth]{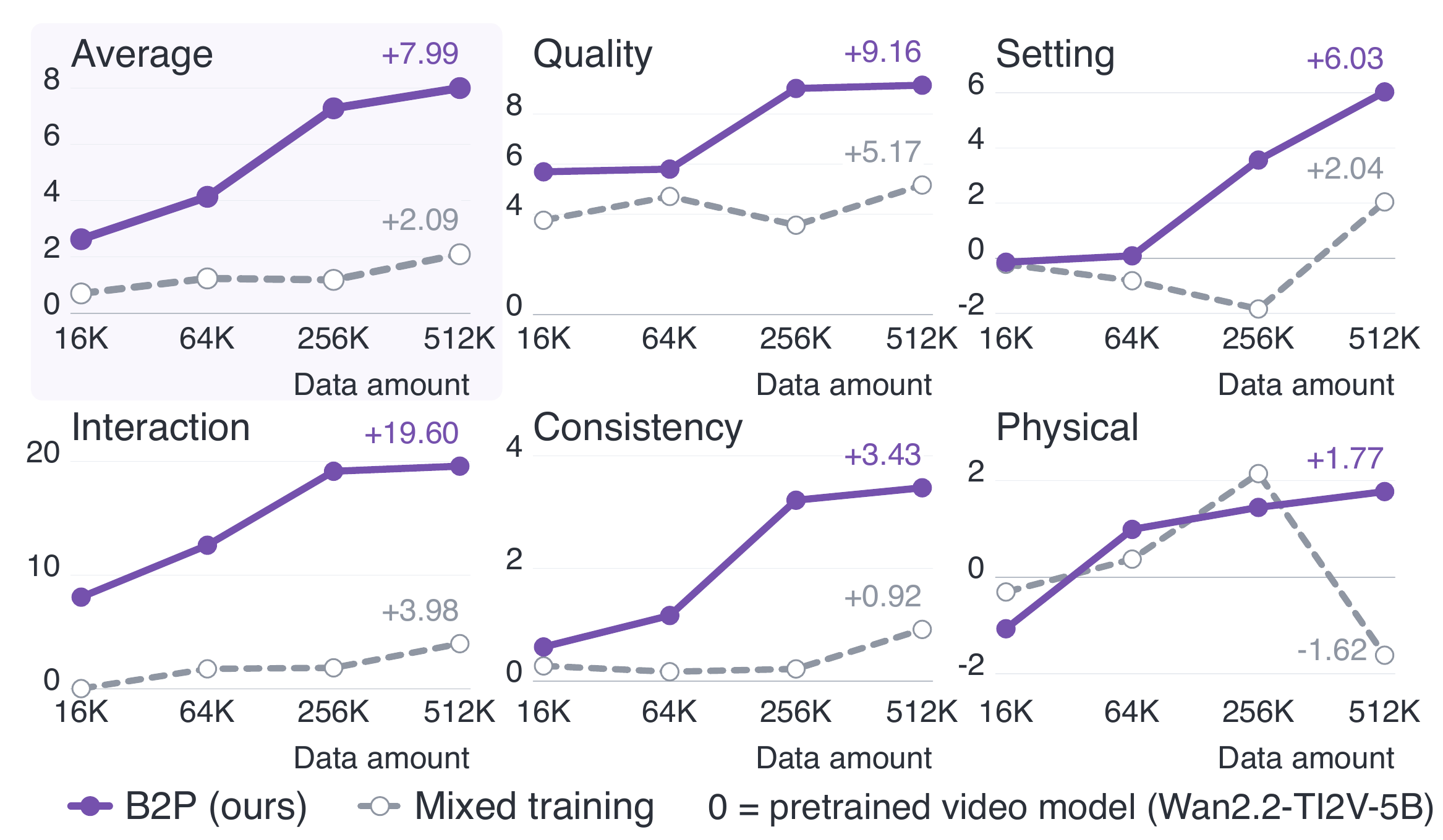}
\vspace{-12pt}
\caption{\textbf{BDL data scaling} with fixed 42k PAA videos. Values are WBench-point gains over
Wan2.2-TI2V-5B.}
\label{fig:phase0_scaling_curve}
\vspace{-8pt}
\end{figure}

\begin{figure}[t]
\centering
\includegraphics[width=\columnwidth]{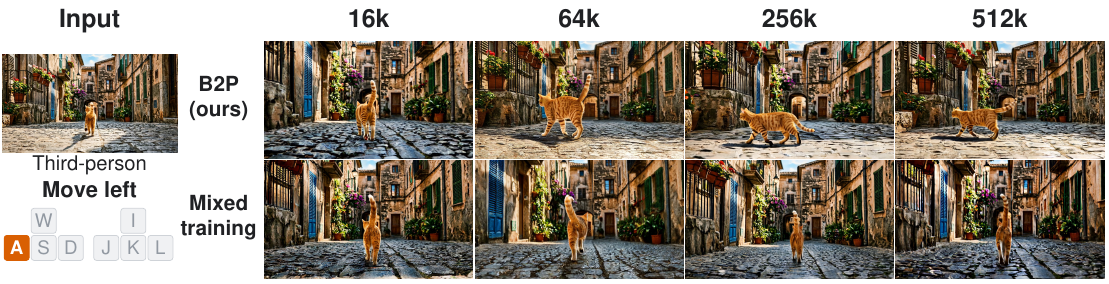}
\vspace{-15pt}
\caption{\textbf{Qualitative scaling comparison} of B2P and mixed training across four BDL dataset sizes from 16k to 512k videos.}
\label{fig:scaling_qualitative}
\vspace{-15pt}
\end{figure}

Figure~\ref{fig:phase0_scaling_curve} shows gains over the pretrained
video model. From 16k to 512k, B2P's Average and all five dimension
scores improve consistently. Average increases by 5.36 points, versus
1.39 for mixed training.
B2P’s gain curves rise more steeply overall than those of mixed training, with larger cumulative gains in every dimension, indicating greater benefits from the same data increase under fixed precise action supervision.
Figure~\ref{fig:scaling_qualitative} shows this trend qualitatively.
B2P shows poor leftward control at 16k and partial control at 64k,
where the cat becomes overly bulky. Control improves markedly at 256k,
but the cat's tail droops. At 512k, comparable control is maintained
while preserving the input's raised tail, yielding better subject consistency
and a more natural appearance. Mixed training fails to produce the requested leftward movement at all four scales. This example illustrates improvements in both action control and subject consistency as the BDL training data scales.

\vspace{-15pt}
\paragraph{Effectiveness of W-ADE data construction.}
\label{sec:agentic_engine}
To assess whether W-ADE produces more effective training data, we
compare it with a handcrafted data-generation approach at 4k and 16k
(Table~\ref{tab:agentic_engine}, \#1 vs.\ \#2 and \#7 vs.\ \#8, respectively).
The handcrafted approach uses a manually curated vocabulary of 219 background
descriptions and 36 subject entries. For each video, the handcrafted approach randomly samples a background, a subject, and compositional conditions to form the scene description. W-ADE instead directs generation toward underexplored
scenes and motions through coverage-guided planning and feedback-driven refinement. Models are evaluated after 2,000 BDL updates using the same batch size and shared evaluation protocol.

In Table~\ref{tab:agentic_engine}, W-ADE at 4k (\#1) and 16k (\#7)
improves over handcrafted data (\#2 and \#8) by 0.93 and 1.95 Average
points and 0.13 and 4.51 Interaction points, respectively. At 16k,
\#7 also improves Quality, Consistency, and Physical by 3.36, 1.27,
and 2.14 points over \#8, while Setting decreases by 1.54.
These results support coverage-guided construction over random
vocabulary composition for effective BDL training data. The substantially larger Average and Interaction gains at 16k show that W-ADE’s advantages become more pronounced at larger data scales.

\vspace{-8pt}
\paragraph{W-ADE component analysis.}
We ablate exploration conditions, memory, and generation sources
(Table~\ref{tab:agentic_engine}, \#1 vs.\ \#3--\#6 at 4k and
\#7 vs.\ \#9--\#12 at 16k).
The \textit{w/o exploration conditions} variant removes organization by viewpoint, intended action, and environment category, along with quota-based allocation across these conditions. This tests whether structured exploration helps identify and target coverage gaps.
The memory ablation disables the use of accepted scenes and rejection
feedback to guide content planning within the selected condition.
The single-source variants restrict video generation to Seedance or Wan.

Removing exploration memory or exploration conditions lowers Average
at both scales: by 1.62 and 0.76 points at 4k (\#3 and \#4), and
1.74 and 2.20 points at 16k (\#9 and \#10), respectively.
At 4k, the full engine scores 0.03 Interaction points below \#3 and
0.23 above \#4; at 16k, removing these components reduces Interaction
by 4.71 and 4.31 points. These results support the complementary roles
of condition-level coverage allocation and memory-guided content planning.
At 16k, Full W-ADE (\#7) leads in Average and four of the five dimensions,
while \#9 has the highest Setting score. Seedance-only (\#11) and
Wan-only (\#12) lower Average by 0.76 and 2.71 points and Interaction
by 1.95 and 3.50 points, respectively. At 4k, however, Seedance-only
(\#5) exceeds the full engine (\#1) by 0.56 Average and 1.18 Interaction
points. This reversal suggests that the advantage of a stronger
generation source can be offset by greater data diversity at larger scales.
\begin{table}[t]
\centering
\caption{\textbf{W-ADE ablations} of data construction and individual
components. Handcrafted uses vocabulary-based generation;
Conditions denotes exploration conditions.
Bold rows mark full W-ADE at each BDL scale; red arrows indicate decreases relative to the full W-ADE model at the corresponding BDL data scale.}
\vspace{-8pt}
\label{tab:agentic_engine}
\label{tab:agentic_modules}
\setlength{\tabcolsep}{0pt}
\renewcommand{\arraystretch}{1.0}
\setlength{\aboverulesep}{1pt}
\setlength{\belowrulesep}{1pt}
\footnotesize
\def\wadehead#1{#1 & {}}
\def\wadecell#1#2{#1 & {\fontsize{6}{6}\selectfont #2}}
\setbox0=\hbox{%
\begin{tabular}{@{}r@{\hspace{3pt}}l@{\hspace{4pt}}*{6}{c@{\hspace{0.7pt}}l@{\hspace{2pt}}}@{}}
\toprule
\multicolumn{2}{@{}l}{Configuration} & \wadehead{Avg.} & \wadehead{Qual.} & \wadehead{Set.} & \wadehead{Inter.} & \wadehead{Cons.} & \wadehead{Phys.} \\
\midrule
\#1 & \textbf{Full (4k)} & \wadehead{\textbf{74.08}} & \wadehead{\textbf{81.10}} & \wadehead{\textbf{74.15}} & \wadehead{\textbf{65.39}} & \wadehead{\textbf{87.53}} & \wadehead{\textbf{62.25}} \\
\#2 & Handcrafted & \wadecell{73.15}{\textcolor{red}{$\downarrow$0.93}} & \wadecell{77.04}{\textcolor{red}{$\downarrow$4.06}} & \wadecell{72.06}{\textcolor{red}{$\downarrow$2.09}} & \wadecell{65.26}{\textcolor{red}{$\downarrow$0.13}} & \wadecell{87.26}{\textcolor{red}{$\downarrow$0.27}} & \wadecell{64.11}{} \\
\cmidrule(lr){1-14}
\#3 & w/o memory & \wadecell{72.46}{\textcolor{red}{$\downarrow$1.62}} & \wadecell{77.32}{\textcolor{red}{$\downarrow$3.78}} & \wadecell{70.49}{\textcolor{red}{$\downarrow$3.66}} & \wadecell{65.42}{} & \wadecell{86.76}{\textcolor{red}{$\downarrow$0.77}} & \wadecell{62.34}{} \\
\#4 & w/o conditions & \wadecell{73.32}{\textcolor{red}{$\downarrow$0.76}} & \wadecell{78.00}{\textcolor{red}{$\downarrow$3.10}} & \wadecell{71.41}{\textcolor{red}{$\downarrow$2.74}} & \wadecell{65.16}{\textcolor{red}{$\downarrow$0.23}} & \wadecell{86.98}{\textcolor{red}{$\downarrow$0.55}} & \wadecell{65.04}{} \\
\#5 & Seedance-only & \wadecell{74.64}{} & \wadecell{79.46}{\textcolor{red}{$\downarrow$1.64}} & \wadecell{72.97}{\textcolor{red}{$\downarrow$1.18}} & \wadecell{66.57}{} & \wadecell{87.86}{} & \wadecell{66.34}{} \\
\#6 & Wan-only & \wadecell{73.63}{\textcolor{red}{$\downarrow$0.45}} & \wadecell{80.66}{\textcolor{red}{$\downarrow$0.44}} & \wadecell{73.93}{\textcolor{red}{$\downarrow$0.22}} & \wadecell{64.28}{\textcolor{red}{$\downarrow$1.11}} & \wadecell{87.53}{} & \wadecell{61.75}{\textcolor{red}{$\downarrow$0.50}} \\
\midrule
\#7 & \textbf{Full (16k)} & \wadehead{\textbf{75.43}} & \wadehead{\textbf{81.22}} & \wadehead{\textbf{73.50}} & \wadehead{\textbf{68.11}} & \wadehead{\textbf{88.47}} & \wadehead{\textbf{65.86}} \\
\#8 & Handcrafted & \wadecell{73.48}{\textcolor{red}{$\downarrow$1.95}} & \wadecell{77.86}{\textcolor{red}{$\downarrow$3.36}} & \wadecell{75.04}{} & \wadecell{63.60}{\textcolor{red}{$\downarrow$4.51}} & \wadecell{87.20}{\textcolor{red}{$\downarrow$1.27}} & \wadecell{63.72}{\textcolor{red}{$\downarrow$2.14}} \\
\cmidrule(lr){1-14}
\#9 & w/o memory & \wadecell{73.69}{\textcolor{red}{$\downarrow$1.74}} & \wadecell{78.44}{\textcolor{red}{$\downarrow$2.78}} & \wadecell{75.76}{} & \wadecell{63.40}{\textcolor{red}{$\downarrow$4.71}} & \wadecell{86.76}{\textcolor{red}{$\downarrow$1.71}} & \wadecell{64.09}{\textcolor{red}{$\downarrow$1.77}} \\
\#10 & w/o conditions & \wadecell{73.23}{\textcolor{red}{$\downarrow$2.20}} & \wadecell{77.49}{\textcolor{red}{$\downarrow$3.73}} & \wadecell{74.08}{} & \wadecell{63.80}{\textcolor{red}{$\downarrow$4.31}} & \wadecell{87.03}{\textcolor{red}{$\downarrow$1.44}} & \wadecell{63.73}{\textcolor{red}{$\downarrow$2.13}} \\
\#11 & Seedance-only & \wadecell{74.67}{\textcolor{red}{$\downarrow$0.76}} & \wadecell{79.48}{\textcolor{red}{$\downarrow$1.74}} & \wadecell{74.59}{} & \wadecell{66.16}{\textcolor{red}{$\downarrow$1.95}} & \wadecell{87.69}{\textcolor{red}{$\downarrow$0.78}} & \wadecell{65.42}{\textcolor{red}{$\downarrow$0.44}} \\
\#12 & Wan-only & \wadecell{72.72}{\textcolor{red}{$\downarrow$2.71}} & \wadecell{80.29}{\textcolor{red}{$\downarrow$0.93}} & \wadecell{69.79}{\textcolor{red}{$\downarrow$3.71}} & \wadecell{64.61}{\textcolor{red}{$\downarrow$3.50}} & \wadecell{87.44}{\textcolor{red}{$\downarrow$1.03}} & \wadecell{61.46}{\textcolor{red}{$\downarrow$4.40}} \\
\bottomrule
\end{tabular}%
}
\ifdim\wd0>\linewidth
  \resizebox{\linewidth}{!}{\box0}%
\else
  \box0
\fi
\vspace{-15pt}
\end{table}
\vspace{-5pt}
\section{Conclusion}
\vspace{-5pt}
We proposed \methodname{}, which combines W-ADE with broad-to-precise training to transfer visual dynamics from general-purpose generators to interactive video world models. Once the model has learned how motion changes the visual world across scenes, limited precise supervision can elicit this capability into accurate control. This learning paradigm reduces reliance on costly large-scale fully supervised data collection, reduces annotation cost, and suggests a new path for advancing interactive world models. Our experiments show that scaling BDL with W-ADE-generated videos steadily improves continuous control in unseen scenes under fixed precise action supervision, establishing an effective scaling axis for interactive world models.
This strategy enables specialized video models to benefit from advances in general-purpose models. Future work will explore whether this agentic data synthesis can also improve other downstream models, such as those for controllable video generation and instruction-guided video editing.

\section*{LLM Usage Statement}
\label{sec:ai_use_statement}

W-ADE used the models listed in Sec.~\ref{sec:experimental_setup} to propose and review scenes, generate training images and videos, and produce scene descriptions. During implementation, the authors used OpenAI Codex to generate portions of the code and reviewed the generated code before incorporating it into the project. During manuscript preparation, GPT Astra was used only for language editing, including minor improvements to
grammar, phrasing, and clarity. All technical content, including the ideas,
methodology, experiments, and analyses, was developed by the authors, who take
full responsibility for the manuscript.

\bibliographystyle{ieeenat_fullname}
\bibliography{main}

\clearpage
\appendix
\section{More Comparison Results}
\label{sec:more_comparisons}
\label{sec:qualitative_supp}
\begin{figure*}[!t]
\centering
\includegraphics[width=\textwidth]{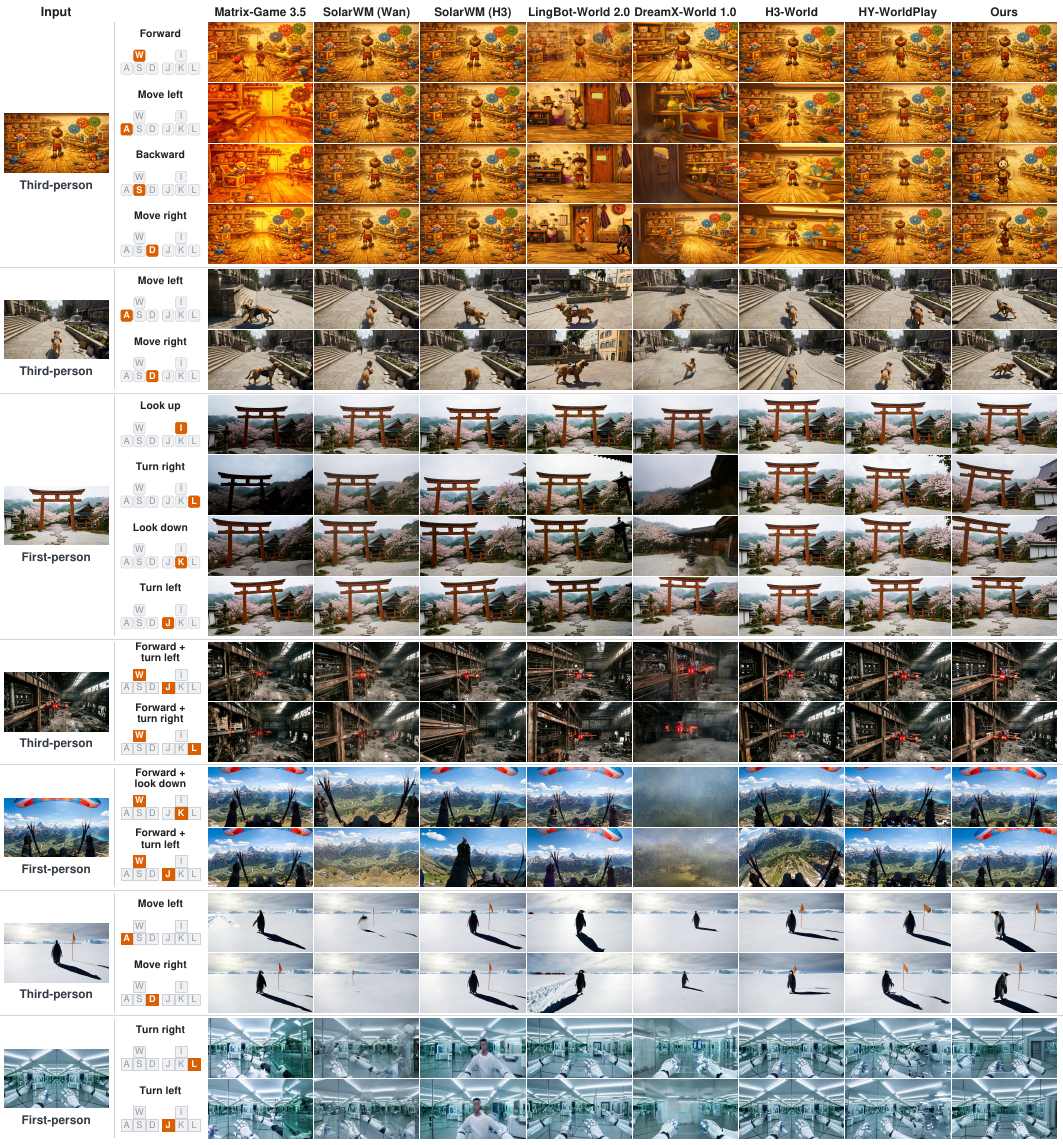}
\caption{\textbf{Qualitative comparison on seven navigation cases.} From top to bottom, the cases show a toy workshop, a dog in a plaza, a cherry-blossom shrine, indoor drone flight, paragliding, a penguin on snow, and a mirrored laboratory. Rows follow the action sequence within each case. Columns show the eight methods at matching frames.}
\label{fig:qualitative_comparison_full}
\end{figure*}

Figure~\ref{fig:qualitative_comparison_full} includes SolarWM (Wan2.2) and H3-World on the three cases shown in the main paper. Four additional cases cover combined translation and rotation, lateral motion, and in-place turns.

In the toy workshop, our puppet turns to face the camera during backward translation and turns sideways for the final rightward step. Our method preserves the shelves and colored gears throughout the sequence. With SolarWM (Wan2.2) and H3-World, the puppet continues to face away during backward translation. In the plaza, our method follows the dog's leftward and rightward movements while preserving the stairs and planter. In SolarWM (Wan2.2), the dog faces down the plaza in both frames. In the shrine, the torii gate shifts left as our camera turns right, revealing the white wall, then returns toward the center during the final left turn. In H3-World, the gate stays near the center across both turns.

In the third-person indoor flight case, the drone moves forward as the command switches from a left turn to a right turn. Our method keeps the red drone in view as the steel beams change orientation in the image. The drone becomes difficult to distinguish from the beams in Matrix-Game 3.5, and the beams lose detail after the switch in DreamX-World. In the first-person paragliding case, our camera looks down into the valley and then turns left along the ridge. The canopy edge and suspension lines remain visible through both actions. SolarWM (Wan2.2) loses these foreground references in the second frame, while DreamX-World obscures both the canopy and the terrain.

In the snow scene, our penguin changes its heading when the command switches from left to right. In SolarWM (Wan2.2), it is barely visible in the second frame. In the mirrored laboratory, our view turns right and then left with the robotic hands in view. In SolarWM (H3), a human figure fills the foreground.

\paragraph{Complete quantitative results.}
Table~\ref{tab:comparison_metrics_full} reports the 19 individual metrics underlying the five dimension scores in Table~\ref{tab:wbench_comparison}.
Higher scores are better throughout. Average is the mean of the five dimension scores. We follow the metric definitions in Appendix~C of WBench.

\section{More Ablation Studies and Discussions}
\label{sec:more_ablations}
\label{sec:additional_experiments}
\subsection{Training-Framework Ablations}
\label{sec:framework_supp}
\label{sec:scaling_supp}
\label{sec:per_metric_supp}
\begin{table}[!ht]
\centering
\caption{\textbf{Stage order and navigation control.} Navigation trajectory at each BDL scale with the same 42k PAA clips. Both orders use 2,000 BDL updates with a batch size of 256 and 1,000 PAA updates with a batch size of 128. PAA alone scores 69.23.}
\label{tab:stage_order}
\resulttable
\begin{tabular*}{\linewidth}{@{\extracolsep{\fill}}ccccc@{}}
\toprule
Training order & 16k BDL & 64k BDL & 256k BDL & 512k BDL \\
\midrule
PAA $\rightarrow$ BDL & 66.32 & 65.71 & 66.99 & 66.92 \\
BDL $\rightarrow$ PAA (ours) & \textbf{72.20} & \textbf{76.77} & \textbf{83.28} & \textbf{83.73} \\
Difference & +5.88 & +11.06 & +16.29 & +16.81 \\
\bottomrule
\end{tabular*}
\end{table}

\paragraph{Training configurations.}
We compare two ways of using coarse-intent videos and frame-aligned action supervision under the same total training-example budget. Full B2P first learns broad visual dynamics priors from BDL videos generated with intended actions, then uses PAA clips with frame-aligned action labels to align these priors with input actions. Mixed training (w/o staged training) samples clips uniformly from the pooled datasets throughout training, so each source contributes in proportion to its size.

At each BDL scale, both configurations use the same BDL clips and the same 42k PAA clips, start from the same pretrained weights, and process 640,000 training examples. Mixed training runs for 2,500 steps with a batch size of 256. Full B2P runs for 2,000 BDL steps with a batch size of 256, followed by 1,000 PAA steps with a batch size of 128. Full B2P processes 128,000 PAA examples at every BDL scale, whereas the expected number of PAA examples seen during mixed training decreases as the BDL pool grows. Figure~\ref{fig:phase0_scaling_curve} therefore compares the two configurations as a whole, including how each allocates the shared training budget. At 16k and 64k BDL, mixed training processes more PAA examples in expectation than Full B2P (about 463k and 254k vs.\ 128k) yet scores lower on Navigation trajectory (Table~\ref{tab:framework_metrics}).

\begin{table*}[!tp]
\begin{minipage}{\textwidth}
\centering
\captionof{table}{\textbf{Eight methods on WBench navigation.} AwakenWM ranks first on six of the 19 metrics and in the top two on 12, more than any other method. Red bold and blue underline mark the highest and second-highest scores per metric, including ties.}
\label{tab:comparison_metrics_full}
\resulttable
\begin{tabular*}{\textwidth}{@{\extracolsep{\fill}}ccccccccc@{}}
\toprule
Metric & \shortstack{Matrix-Game\\3.5} & \shortstack{SolarWM\\(Wan2.2)} & \shortstack{SolarWM\\(H3)} & \shortstack{LingBot-\\World 2.0} & \shortstack{DreamX-\\World} & H3-World & \shortstack{HY-\\WorldPlay} & Ours \\
\midrule
\multicolumn{9}{c}{\textbf{Quality}} \\
Aesthetic quality & 63.13 & 65.00 & \secondbest{66.43} & 65.23 & 61.73 & 66.04 & 66.22 & \best{66.99} \\
Imaging quality & 67.24 & 67.38 & 67.49 & \best{68.73} & 65.42 & 67.23 & 68.66 & \secondbest{68.70} \\
Motion smoothness & 96.27 & \secondbest{98.09} & 97.51 & 96.79 & 94.68 & 97.63 & \best{98.18} & 96.99 \\
HPSv3 quality & 63.80 & 71.70 & 73.19 & 73.27 & 59.77 & 77.59 & \secondbest{79.25} & \best{82.25} \\
Temporal flickering & 90.55 & \secondbest{93.45} & \secondbest{93.45} & 91.50 & 90.64 & \best{93.88} & 93.22 & 92.18 \\
Dynamic degree & \secondbest{98.73} & 77.85 & 73.42 & 96.84 & \best{100.00} & 70.89 & 79.11 & \secondbest{98.73} \\
\midrule
\multicolumn{9}{c}{\textbf{Setting}} \\
Scene adherence & 62.78 & 51.33 & 56.20 & \best{69.94} & 58.67 & 50.44 & 52.59 & \secondbest{63.92} \\
Subject adherence & 85.14 & 78.24 & 84.19 & \secondbest{89.86} & 86.76 & 86.49 & 87.84 & \best{92.97} \\
\midrule
\multicolumn{9}{c}{\textbf{Interaction}} \\
Navigation trajectory & \secondbest{82.87} & 79.52 & 77.16 & 76.87 & 82.42 & 63.13 & 72.00 & \best{83.73} \\
\midrule
\multicolumn{9}{c}{\textbf{Consistency}} \\
Background consistency & 93.18 & 95.37 & \secondbest{96.36} & 93.88 & 90.58 & 96.06 & \best{96.44} & 95.77 \\
Perspective consistency & 84.03 & 85.16 & 91.76 & 90.66 & 70.95 & \best{93.40} & 85.00 & \secondbest{91.98} \\
Subject consistency & 86.79 & 90.33 & \secondbest{94.30} & 91.00 & 86.27 & \best{95.54} & 93.96 & 92.37 \\
Photometric consistency & 82.04 & \best{87.07} & \secondbest{86.24} & 82.42 & 81.03 & 84.48 & 84.65 & 84.11 \\
Spatial consistency & 92.91 & 93.61 & \secondbest{95.49} & 89.27 & 87.41 & 89.43 & \best{96.23} & 93.97 \\
Segment continuity & \secondbest{99.37} & \best{100.00} & \secondbest{99.37} & 96.84 & 98.73 & \secondbest{99.37} & \best{100.00} & \best{100.00} \\
Geometric consistency & 94.23 & 96.27 & 96.49 & 93.65 & 90.10 & 96.41 & \best{97.18} & \secondbest{97.10} \\
Gated spatial consistency & \secondbest{73.63} & 57.67 & 55.51 & 69.79 & \best{85.97} & 47.72 & 49.72 & 71.10 \\
\midrule
\multicolumn{9}{c}{\textbf{Physical}} \\
Visual plausibility & 59.20 & 60.84 & 62.20 & 60.68 & 57.38 & \best{63.30} & 62.65 & \secondbest{62.91} \\
Causal fidelity & 54.97 & 54.90 & 64.27 & 62.47 & 56.64 & 66.91 & \secondbest{69.26} & \best{69.66} \\
\bottomrule
\end{tabular*}
\end{minipage}\par\vspace*{8pt}
\par\medskip\noindent\begin{minipage}[t]{\columnwidth}
\paragraph{Quality.} Aesthetic quality measures visual appeal, Imaging quality measures image fidelity, and HPSv3 quality estimates human preference. Motion smoothness measures frame-to-frame motion regularity, Temporal flickering measures frame-to-frame pixel stability, and Dynamic degree measures the fraction of clips with sufficient motion.

\paragraph{Setting and Interaction.} Scene adherence checks initially visible and subsequently revealed scene elements. Subject adherence checks the specified appearance and motion. Navigation trajectory measures camera-path accuracy and the consistency of repeated actions across turns.
\end{minipage}\hfill\begin{minipage}[t]{\columnwidth}
\paragraph{Consistency.} Background and Subject consistency measure appearance stability across frames. Perspective consistency measures how steadily the visible subject stays in frame. Spatial consistency compares the initial and return views on a round trip. Gated spatial consistency discounts that similarity when the intervening views barely change. Segment continuity measures the fraction of clips without a detected cut. Geometric and Photometric consistency measure agreement in structure and appearance across reprojected views.

\paragraph{Physical.} Visual plausibility measures whether the depicted scene and motion look physically plausible. Causal fidelity measures whether actions have the expected consequences under the specified physical rules.
\end{minipage}
\par\vspace{6pt}\noindent\rule{\textwidth}{0.4pt}
\end{table*}

\paragraph{Effect of stage order on navigation control.}
To isolate the effect of stage order, we reverse BDL and PAA while keeping the number of updates and the batch size fixed for each stage. In the reverse schedule (PAA $\rightarrow$ BDL), we start from the PAA-alone checkpoint and continue training on BDL clips. Table~\ref{tab:stage_order} summarizes the Navigation trajectory scores from Table~\ref{tab:framework_metrics}. Finishing with PAA yields higher scores at all four scales. At every scale, the reverse schedule scores below the PAA-alone reference of 69.23, whereas Full B2P scores above it. On the Quality dimension, the reverse schedule is higher only at 16k (81.64 vs.\ 80.85).

\paragraph{Staged and mixed training.}
With the same 512k BDL and 42k PAA clips and a budget of 640,000 training examples, Full B2P improves Interaction from 68.11 to 83.73 and Average from 74.81 to 80.71 over mixed training (Table~\ref{tab:training_framework}).

\begin{table*}[p]
\begin{minipage}{\textwidth}
\centering
\captionof{table}{\textbf{B2P ablations across four BDL scales.} Each BDL scale compares four configurations. The reference models are the pretrained Wan2.2-TI2V-5B and PAA alone (w/o BDL). All configurations with PAA use 42k PAA clips. Light blue marks Full B2P.}
\label{tab:framework_metrics}
\resulttable
\begin{tabular*}{\textwidth}{@{\extracolsep{\fill}}ccccccFcccF@{}}
\toprule
 & \multicolumn{2}{c}{\textbf{Reference models}} & \multicolumn{4}{c}{\textbf{16k BDL}} & \multicolumn{4}{c}{\textbf{64k BDL}} \\
\cmidrule(lr){2-3} \cmidrule(lr){4-7} \cmidrule(lr){8-11}
Metric & \shortstack{Wan2.2-\\TI2V-5B} & \shortstack{w/o\\BDL} & \shortstack{w/o\\PAA} & \shortstack{w/o staged\\training} & \shortstack{PAA $\to$\\BDL} & \shortstack{Full\\B2P} & \shortstack{w/o\\PAA} & \shortstack{w/o staged\\training} & \shortstack{PAA $\to$\\BDL} & \shortstack{Full\\B2P} \\
\midrule
\multicolumn{11}{c}{\textbf{Quality}} \\
Aesthetic quality & 67.32 & 67.37 & 68.27 & 67.73 & 67.64 & 67.53 & 68.21 & 68.07 & 67.68 & 68.23 \\
Imaging quality & 67.27 & 68.40 & 69.17 & 68.39 & 68.34 & 68.62 & 68.58 & 68.04 & 68.78 & 67.89 \\
Motion smoothness & 98.44 & 97.95 & 98.34 & 97.85 & 97.59 & 97.54 & 98.33 & 97.64 & 98.00 & 97.90 \\
HPSv3 quality & 81.87 & 82.89 & 85.38 & 83.54 & 83.98 & 82.91 & 84.92 & 83.19 & 84.02 & 83.54 \\
Temporal flickering & 96.15 & 94.96 & 95.30 & 94.58 & 93.15 & 93.81 & 94.85 & 94.53 & 94.52 & 94.76 \\
Dynamic degree & 39.87 & 53.16 & 70.89 & 61.39 & 79.11 & 74.68 & 69.62 & 67.72 & 59.49 & 73.42 \\
\addlinespace[2pt]
\multicolumn{11}{c}{\textbf{Setting}} \\
Scene adherence & 53.35 & 55.13 & 54.43 & 50.76 & 50.38 & 53.61 & 53.35 & 51.46 & 50.95 & 54.75 \\
Subject adherence & 91.49 & 89.73 & 92.57 & 93.65 & 91.89 & 90.95 & 91.08 & 91.76 & 91.08 & 90.27 \\
\addlinespace[2pt]
\multicolumn{11}{c}{\textbf{Interaction}} \\
Navigation trajectory & 64.13 & 69.23 & 68.11 & 64.15 & 66.32 & 72.20 & 68.49 & 65.89 & 65.71 & 76.77 \\
\addlinespace[2pt]
\multicolumn{11}{c}{\textbf{Consistency}} \\
Background consistency & 96.42 & 96.99 & 97.19 & 96.85 & 96.76 & 96.67 & 97.28 & 96.76 & 97.00 & 96.84 \\
Perspective consistency & 92.80 & 94.28 & 95.58 & 94.44 & 95.33 & 92.45 & 95.13 & 94.07 & 94.55 & 93.09 \\
Subject consistency & 93.04 & 94.03 & 94.61 & 93.84 & 93.22 & 91.94 & 94.26 & 93.40 & 93.41 & 93.30 \\
Photometric consistency & 85.79 & 85.90 & 85.34 & 84.71 & 82.36 & 84.34 & 85.34 & 85.15 & 84.15 & 86.90 \\
Spatial consistency & 93.19 & 95.17 & 92.55 & 92.63 & 91.10 & 93.73 & 92.47 & 92.85 & 92.66 & 95.36 \\
Segment continuity & 100.00 & 99.37 & 100.00 & 100.00 & 100.00 & 100.00 & 100.00 & 100.00 & 100.00 & 100.00 \\
Geometric consistency & 97.29 & 97.67 & 97.25 & 96.81 & 96.30 & 97.16 & 97.45 & 96.57 & 97.13 & 97.39 \\
Gated spatial consistency & 40.44 & 37.89 & 45.23 & 41.83 & 51.13 & 47.51 & 44.99 & 41.48 & 42.60 & 45.38 \\
\addlinespace[2pt]
\multicolumn{11}{c}{\textbf{Physical}} \\
Visual plausibility & 63.72 & 63.60 & 64.55 & 64.06 & 64.06 & 63.37 & 64.62 & 64.13 & 64.44 & 66.08 \\
Causal fidelity & 65.29 & 62.51 & 67.18 & 64.34 & 64.69 & 63.52 & 67.12 & 65.64 & 64.93 & 64.92 \\
\bottomrule
\end{tabular*}
\end{minipage}\par\vspace{9pt}
\begin{minipage}{\textwidth}
\centering
\resulttable
\begin{tabular*}{\textwidth}{@{\extracolsep{\fill}}ccccFcccF@{}}
\toprule
 & \multicolumn{4}{c}{\textbf{256k BDL}} & \multicolumn{4}{c}{\textbf{512k BDL}} \\
\cmidrule(lr){2-5} \cmidrule(lr){6-9}
Metric & \shortstack{w/o\\PAA} & \shortstack{w/o staged\\training} & \shortstack{PAA $\to$\\BDL} & \shortstack{Full\\B2P} & \shortstack{w/o\\PAA} & \shortstack{w/o staged\\training} & \shortstack{PAA $\to$\\BDL} & \shortstack{Full\\B2P} \\
\midrule
\multicolumn{9}{c}{\textbf{Quality}} \\
Aesthetic quality & 67.16 & 68.67 & 67.30 & 66.84 & 67.99 & 68.15 & 68.15 & 66.99 \\
Imaging quality & 69.03 & 68.35 & 68.68 & 69.31 & 68.70 & 68.11 & 69.05 & 68.70 \\
Motion smoothness & 97.41 & 98.14 & 97.59 & 96.79 & 97.72 & 97.86 & 98.15 & 96.99 \\
HPSv3 quality & 83.97 & 84.48 & 83.01 & 82.29 & 84.60 & 83.75 & 85.12 & 82.25 \\
Temporal flickering & 92.83 & 95.07 & 93.30 & 91.72 & 93.45 & 94.44 & 94.49 & 92.18 \\
Dynamic degree & 87.34 & 57.59 & 74.68 & 98.10 & 89.87 & 69.62 & 56.33 & 98.73 \\
\addlinespace[2pt]
\multicolumn{9}{c}{\textbf{Setting}} \\
Scene adherence & 55.13 & 50.76 & 51.01 & 66.01 & 56.01 & 53.92 & 50.32 & 63.92 \\
Subject adherence & 95.14 & 90.41 & 92.84 & 85.95 & 94.73 & 95.00 & 91.89 & 92.97 \\
\addlinespace[2pt]
\multicolumn{9}{c}{\textbf{Interaction}} \\
Navigation trajectory & 69.03 & 65.98 & 66.99 & 83.28 & 70.20 & 68.11 & 66.92 & 83.73 \\
\addlinespace[2pt]
\multicolumn{9}{c}{\textbf{Consistency}} \\
Background consistency & 96.18 & 97.45 & 96.46 & 95.51 & 96.59 & 96.75 & 97.46 & 95.77 \\
Perspective consistency & 94.29 & 94.89 & 93.85 & 89.93 & 94.67 & 95.31 & 94.28 & 91.98 \\
Subject consistency & 93.58 & 94.05 & 93.24 & 91.80 & 93.80 & 93.55 & 94.41 & 92.37 \\
Photometric consistency & 82.18 & 85.65 & 82.73 & 83.67 & 83.40 & 83.98 & 84.34 & 84.11 \\
Spatial consistency & 89.00 & 93.89 & 90.92 & 93.11 & 90.66 & 91.98 & 93.52 & 93.97 \\
Segment continuity & 99.37 & 100.00 & 100.00 & 100.00 & 100.00 & 100.00 & 99.37 & 100.00 \\
Geometric consistency & 96.61 & 97.20 & 96.12 & 96.93 & 96.86 & 97.02 & 97.21 & 97.10 \\
Gated spatial consistency & 56.97 & 37.55 & 51.10 & 73.68 & 58.03 & 47.70 & 38.83 & 71.10 \\
\addlinespace[2pt]
\multicolumn{9}{c}{\textbf{Physical}} \\
Visual plausibility & 63.82 & 64.99 & 63.06 & 62.88 & 64.02 & 63.68 & 64.88 & 62.91 \\
Causal fidelity & 67.98 & 68.32 & 61.94 & 69.03 & 67.98 & 62.11 & 65.29 & 69.66 \\
\bottomrule
\end{tabular*}
\end{minipage}
\end{table*}
\twocolumn[{
\begin{minipage}{\textwidth}
\centering
\captionof{table}{\textbf{W-ADE ablations at 4k and 16k BDL clips.} Scores are measured before PAA. Handcrafted uses vocabulary-based generation. Memory and conditions refer to exploration memory and exploration conditions. Light blue marks Full W-ADE.}
\label{tab:engine_metrics}
\resulttable
\begin{tabular*}{\textwidth}{@{\extracolsep{\fill}}cFcccccFccccc@{}}
\toprule
 & \multicolumn{6}{c}{\textbf{4k BDL}} & \multicolumn{6}{c}{\textbf{16k BDL}} \\
\cmidrule(lr){2-7}\cmidrule(lr){8-13}
Metric & \shortstack{Full\\(4k)} & Handcrafted & \shortstack{w/o\\memory} & \shortstack{w/o\\conditions} & \shortstack{Seedance-\\only} & Wan-only & \shortstack{Full\\(16k)} & Handcrafted & \shortstack{w/o\\memory} & \shortstack{w/o\\conditions} & \shortstack{Seedance-\\only} & Wan-only \\
\midrule
\multicolumn{13}{c}{\textbf{Quality}} \\
Aesthetic quality & 66.95 & 67.59 & 67.98 & 67.62 & 67.45 & 67.21 & 68.27 & 67.52 & 67.20 & 67.64 & 67.76 & 66.78 \\
Imaging quality & 67.90 & 68.47 & 68.13 & 69.28 & 69.03 & 68.29 & 69.17 & 67.84 & 68.09 & 68.16 & 69.18 & 67.30 \\
Motion smoothness & 96.80 & 98.18 & 97.66 & 97.90 & 98.06 & 97.45 & 98.34 & 97.92 & 97.49 & 97.66 & 98.01 & 96.97 \\
HPSv3 quality & 82.02 & 84.58 & 83.61 & 84.55 & 84.35 & 82.60 & 85.38 & 82.45 & 82.34 & 83.20 & 84.07 & 81.63 \\
Temporal flickering & 91.89 & 94.66 & 94.02 & 94.22 & 93.92 & 93.12 & 95.30 & 94.49 & 93.48 & 93.87 & 94.55 & 92.47 \\
Dynamic degree & 81.01 & 48.73 & 52.53 & 54.43 & 63.92 & 75.32 & 70.89 & 56.96 & 62.03 & 54.43 & 63.29 & 76.58 \\
\addlinespace[2pt]
\multicolumn{13}{c}{\textbf{Setting}} \\
Scene adherence & 55.19 & 51.01 & 50.57 & 51.20 & 54.05 & 54.62 & 54.43 & 54.94 & 56.39 & 55.32 & 57.28 & 50.25 \\
Subject adherence & 93.11 & 93.11 & 90.41 & 91.62 & 91.89 & 93.24 & 92.57 & 95.14 & 95.14 & 92.84 & 91.89 & 89.32 \\
\addlinespace[2pt]
\multicolumn{13}{c}{\textbf{Interaction}} \\
Navigation trajectory & 65.39 & 65.26 & 65.42 & 65.16 & 66.57 & 64.28 & 68.11 & 63.60 & 63.40 & 63.80 & 66.16 & 64.61 \\
\addlinespace[2pt]
\multicolumn{13}{c}{\textbf{Consistency}} \\
Background consistency & 95.79 & 96.94 & 96.78 & 96.89 & 96.56 & 95.91 & 97.19 & 96.23 & 96.18 & 96.47 & 96.61 & 95.95 \\
Perspective consistency & 93.51 & 95.28 & 93.04 & 93.56 & 93.95 & 93.16 & 95.58 & 93.38 & 91.81 & 92.77 & 93.99 & 92.75 \\
Subject consistency & 91.38 & 94.07 & 92.52 & 92.90 & 93.75 & 91.34 & 94.61 & 92.55 & 92.14 & 92.18 & 93.71 & 91.44 \\
Photometric consistency & 80.69 & 84.73 & 83.70 & 83.66 & 83.69 & 82.42 & 85.34 & 84.03 & 82.16 & 83.19 & 84.69 & 81.16 \\
Spatial consistency & 88.49 & 93.92 & 93.46 & 93.31 & 92.05 & 90.13 & 92.55 & 92.74 & 91.95 & 92.47 & 92.66 & 88.84 \\
Segment continuity & 100.00 & 100.00 & 100.00 & 100.00 & 100.00 & 100.00 & 100.00 & 100.00 & 100.00 & 100.00 & 100.00 & 99.37 \\
Geometric consistency & 95.38 & 96.87 & 96.22 & 96.49 & 96.66 & 95.61 & 97.25 & 95.95 & 94.94 & 96.14 & 96.61 & 95.22 \\
Gated spatial consistency & 54.96 & 36.25 & 38.34 & 39.04 & 46.20 & 51.69 & 45.23 & 42.73 & 44.89 & 43.05 & 43.26 & 54.78 \\
\addlinespace[2pt]
\multicolumn{13}{c}{\textbf{Physical}} \\
Visual plausibility & 61.69 & 64.36 & 63.44 & 64.12 & 64.01 & 62.40 & 64.55 & 63.19 & 62.64 & 63.28 & 64.05 & 62.58 \\
Causal fidelity & 62.81 & 63.87 & 61.24 & 65.97 & 68.67 & 61.10 & 67.18 & 64.25 & 65.55 & 64.17 & 66.80 & 60.34 \\
\bottomrule
\end{tabular*}
\end{minipage}\par\vspace*{25pt}
}]
\subsection{Effect of W-ADE Data Construction}
We compare how well models learn to follow navigation commands from BDL videos constructed by different strategies. At each scale (4k or 16k clips), all variants use the same number of clips and train for 2,000 BDL updates with the same batch size. We evaluate at the end of BDL to measure the effect of data construction before PAA introduces frame-aligned action supervision.

\paragraph{Comparison with handcrafted generation.}
At 4k clips, Full W-ADE and random composition from a handcrafted vocabulary achieve similar Navigation trajectory scores (65.39 vs.\ 65.26). At 16k, Full W-ADE improves Navigation trajectory from 63.60 to 68.11 and Average from 73.48 to 75.43 (Table~\ref{tab:agentic_engine}).

\paragraph{Component ablations.}
At 16k, removing exploration memory lowers Navigation trajectory from 68.11 to 63.40. Removing exploration conditions and quota-based allocation lowers it to 63.80. Both variants score higher on Scene adherence (56.39 and 55.32, respectively, vs.\ 54.43 for Full W-ADE; Table~\ref{tab:engine_metrics}). At 4k, Seedance-only scores higher than Full W-ADE on Navigation trajectory (66.57 vs.\ 65.39). At 16k, Full W-ADE scores highest among the six variants (68.11), ahead of Seedance-only (66.16) and Wan-only (64.61).

\subsection{Data Volume Accounting}
\label{sec:data_accounting}
We use 512,000 BDL clips and 42,000 PAA clips, for a total of 554,000 clips. The public SolarWM release lists 1,564,464 preencoded 81-frame samples at 720p, the same clip length and resolution as ours. Our training corpus thus contains 64.6\% fewer samples. At 16 frames per second, our 44,874,000 frames correspond to 779.06 hours, and the 126,721,584 frames in the SolarWM release correspond to 2,200.03 hours, 2.8$\times$ our total.

\twocolumn[{
\section{User Study}
\label{sec:user_study}
\begin{center}
\begin{minipage}{\linewidth}
\centering
\includegraphics[width=0.85\linewidth]{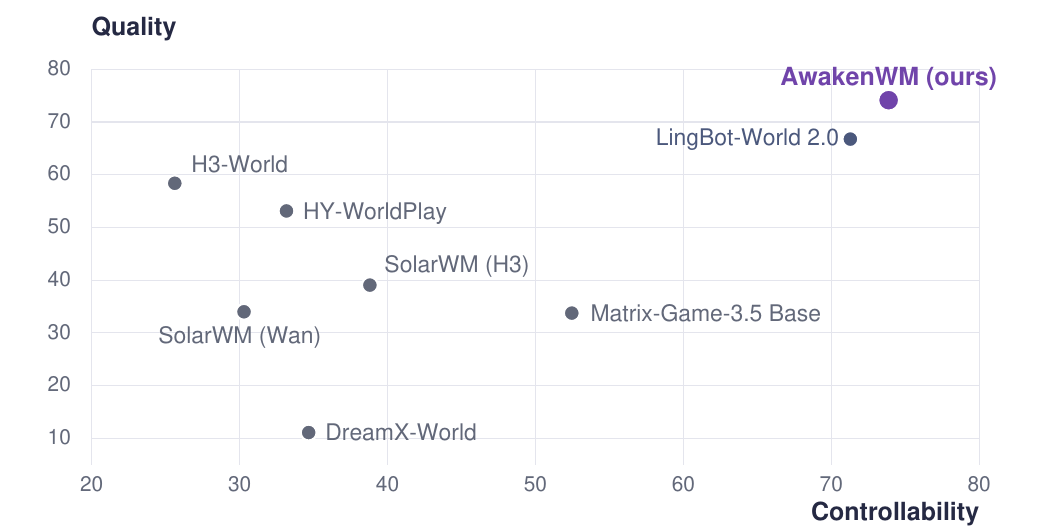}
\captionof{figure}{\textbf{User preferences on WBench.} Mean controllability and quality scores for eight methods.}
\label{fig:user_study}
\par\medskip
\captionof{table}{\textbf{Direct comparisons with AwakenWM.} W and L count votes for AwakenWM and its opponent, respectively. G and P count votes for \emph{both similarly good} and \emph{both similarly poor}.}
\label{tab:user_study_opponents}
\small
\setlength{\tabcolsep}{5.5pt}
\begin{tabular}{cc*{8}{>{\centering\arraybackslash}p{18pt}}}
\toprule
 & & \multicolumn{4}{c}{\textbf{Controllability}} & \multicolumn{4}{c}{\textbf{Quality}} \\
\cmidrule(lr){3-6}\cmidrule(lr){7-10}
Opponent & Comparisons & W & G & P & L & W & G & P & L \\
\midrule
Matrix-Game 3.5 & 27 & 16 & 2 & 1 & 8 & 20 & 0 & 2 & 5 \\
LingBot-World 2.0 & 30 & 19 & 4 & 0 & 7 & 18 & 5 & 0 & 7 \\
SolarWM (Wan2.2) & 29 & 17 & 8 & 1 & 3 & 21 & 3 & 1 & 4 \\
SolarWM (H3) & 25 & 17 & 2 & 0 & 6 & 17 & 3 & 0 & 5 \\
DreamX-World & 30 & 22 & 3 & 0 & 5 & 26 & 1 & 1 & 2 \\
H3-World & 29 & 22 & 2 & 0 & 5 & 14 & 10 & 0 & 5 \\
HY-WorldPlay & 31 & 23 & 4 & 0 & 4 & 19 & 6 & 1 & 5 \\
\midrule
\rowcolor[HTML]{F0EAF8}
All opponents & 201 & 136 & 25 & 2 & 38 & 135 & 28 & 5 & 33 \\
\bottomrule
\end{tabular}
\end{minipage}
\end{center}
}]
\paragraph{Protocol.} We compared eight methods on ten WBench cases (five first-person and five third-person) in an anonymous, method-blinded study. Each questionnaire contained 20 comparisons. In each comparison, respondents viewed two videos generated by different methods for the same WBench case, with synchronized playback and the current action keys highlighted. Examples introduced the viewpoint-dependent controls. Respondents rated controllability and quality separately after both videos had played in full. All respondents were adult volunteers who gave informed consent; only anonymous ratings were collected, so no ethics review was carried out.

\paragraph{Scoring.} A win earned 1 point, \emph{both similarly good} earned 0.5, and a loss or \emph{both similarly poor} earned 0. We report each method's mean score on a 0--100 scale.

\paragraph{Coverage.} The 41 valid submissions covered all 30 questionnaire forms, with at most two submissions per form. The 820 comparisons covered all 280 case--method-pair combinations and yielded 1,640 ratings.

\paragraph{Results.} Against Matrix-Game 3.5, the runner-up on WBench Interaction, respondents preferred AwakenWM by 16 votes to 8 for controllability and 20 to 5 for quality in 27 direct comparisons (Table~\ref{tab:user_study_opponents}). Against LingBot-World 2.0, the runner-up on WBench Average, the corresponding votes were 19 to 7 and 18 to 7 in 30 comparisons. AwakenWM ranked first overall in controllability (73.88) and quality (74.13; Figure~\ref{fig:user_study}).

\end{document}